\documentclass[10pt,twocolumn,letterpaper]{article}
\usepackage[pagenumbers]{cvpr}
\usepackage[T1]{fontenc}
\usepackage{times}
\usepackage{graphicx}
\usepackage{amsmath,amssymb,mathtools}
\usepackage{booktabs,multirow,array}
\usepackage{xcolor}
\usepackage{colortbl}
\usepackage{microtype}
\usepackage{enumitem}
\usepackage{url}
\definecolor{cvprblue}{rgb}{0.21,0.49,0.74}
\usepackage[breaklinks,colorlinks,allcolors=cvprblue]{hyperref}
\makeatletter
\patchcmd{\@maketitle}{\vspace*{24pt}}{\vspace*{4pt}}{}{\errmessage{Could not adjust title spacing}}
\patchcmd{\@maketitle}{\vskip .375in}{\vskip 1.5pt}{}{\errmessage{Could not adjust title top spacing}}
\patchcmd{\@maketitle}{\vspace*{12pt}}{\vspace*{13.55pt}}{}{\errmessage{Could not adjust title bottom spacing}}
\makeatother
\newcommand{\method}{VED-OPD}
\newcommand{\sg}{\operatorname{sg}}
\newcommand{\KL}{D_{\mathrm{KL}}}
\newcommand{\clip}{\operatorname{clip}}
\newcommand{\eps}{\varepsilon}

\title{VED-OPD: Visual Evidence Direction-driven On-Policy Distillation for \\ Medical Visual Reasoning}
\author{Benlu Wang\textsuperscript{1,2,}\thanks{Co-first authors.}\quad Zhenyu Zhang\textsuperscript{7,*}\quad Junda Wang\textsuperscript{1}\quad Jiaqing Yu\textsuperscript{3}\quad Shuo Han\textsuperscript{4}\\
Juncheng Huang\textsuperscript{5}\quad Chin Siang Ong\textsuperscript{2}\quad Qin Qin\textsuperscript{8}\quad Chang Su\textsuperscript{9}\quad Wenqiu Cao\textsuperscript{10}\\
Wuao Liu\textsuperscript{1}\quad Zhipeng Tang\textsuperscript{1}\quad Hong Yu\textsuperscript{6}\quad Zonghai Yao\textsuperscript{6}\\[3pt]
{\small\begin{tabular}[t]{@{}c@{}}
\textsuperscript{1}\,University of Massachusetts Amherst\qquad \textsuperscript{2}\,Yale University\qquad \textsuperscript{3}\,Qingdao University\\
\textsuperscript{4}\,Mayo Clinic\qquad \textsuperscript{5}\,National University of Singapore\qquad \textsuperscript{6}\,University of Massachusetts Lowell\\
\textsuperscript{7}\,Stanford University\qquad \textsuperscript{8}\,University of Illinois Urbana-Champaign\\
\textsuperscript{9}\,University at Buffalo, SUNY\qquad \textsuperscript{10}\,University of Rhode Island
\end{tabular}}}
\hypersetup{
  pdftitle={VED-OPD: Visual Evidence Direction-driven On-Policy Distillation for Medical Visual Reasoning},
  pdfauthor={Benlu Wang, Zhenyu Zhang, Junda Wang, Jiaqing Yu, Shuo Han, Juncheng Huang, Chin Siang Ong, Qin Qin, Chang Su, Wenqiu Cao, Wuao Liu, Zhipeng Tang, Hong Yu, Zonghai Yao}
}

\usepackage{fvextra}
\usepackage{tcolorbox}
\tcbuselibrary{breakable}
\usepackage{needspace}
\newcommand{\mainequationref}[1]{\textup{(\ref*{#1})}}

\begin{document}
\maketitle
\enlargethispage{18pt}
\begin{abstract}
Medical visual reasoning requires models to use relevant image findings, interpreted within their anatomical and multi-view context, to answer clinical questions. On-policy distillation supplies feedback at the student's own decisions, but teacher--student differences can mix visual evidence with medical knowledge and answer preferences. We introduce Visual Evidence Direction-driven On-Policy Distillation (VED-OPD), which identifies an evidence direction by comparing a frozen teacher's predictions under matched clear and locally degraded images while preserving surrounding anatomy and companion views. Agreement between this direction and the teacher--student discrepancy determines a correction budget, allocated across signed support and refutation to construct a bounded visual target around the student. We characterize the effective supervision induced by VED-OPD and establish a bound on its displacement from the student. On the held-out test split of the training-source benchmark, our 4B student achieves 45.56\% accuracy, exceeding direct OPD by 5.00 percentage points and the strongest reported directed-distillation baseline by 3.34 points. It also outperforms several substantially larger open-weight models as well as closed-source models. VED-OPD also generalizes to unseen medical visual reasoning benchmarks, improving over the base student by 2.64--10.00 points and the closest directed-distillation baseline by 3.08--7.66 points. Comprehensive analyses connect these gains to evidence-directed learning at complementary levels: alignment enriches clinical content in the corrections, the budgeted target retains this emphasis, the student shows stronger correctness across option orders and benefits from image input; and its correct-answer rationales combine broad visual-finding coverage with fewer conflicts than the closest baseline. Together, these findings support using visual evidence to select and bound supervision, connecting what the student is taught with the image findings it uses and communicates.
\end{abstract}

\begin{figure}[t]
\centering
\includegraphics[width=\linewidth]{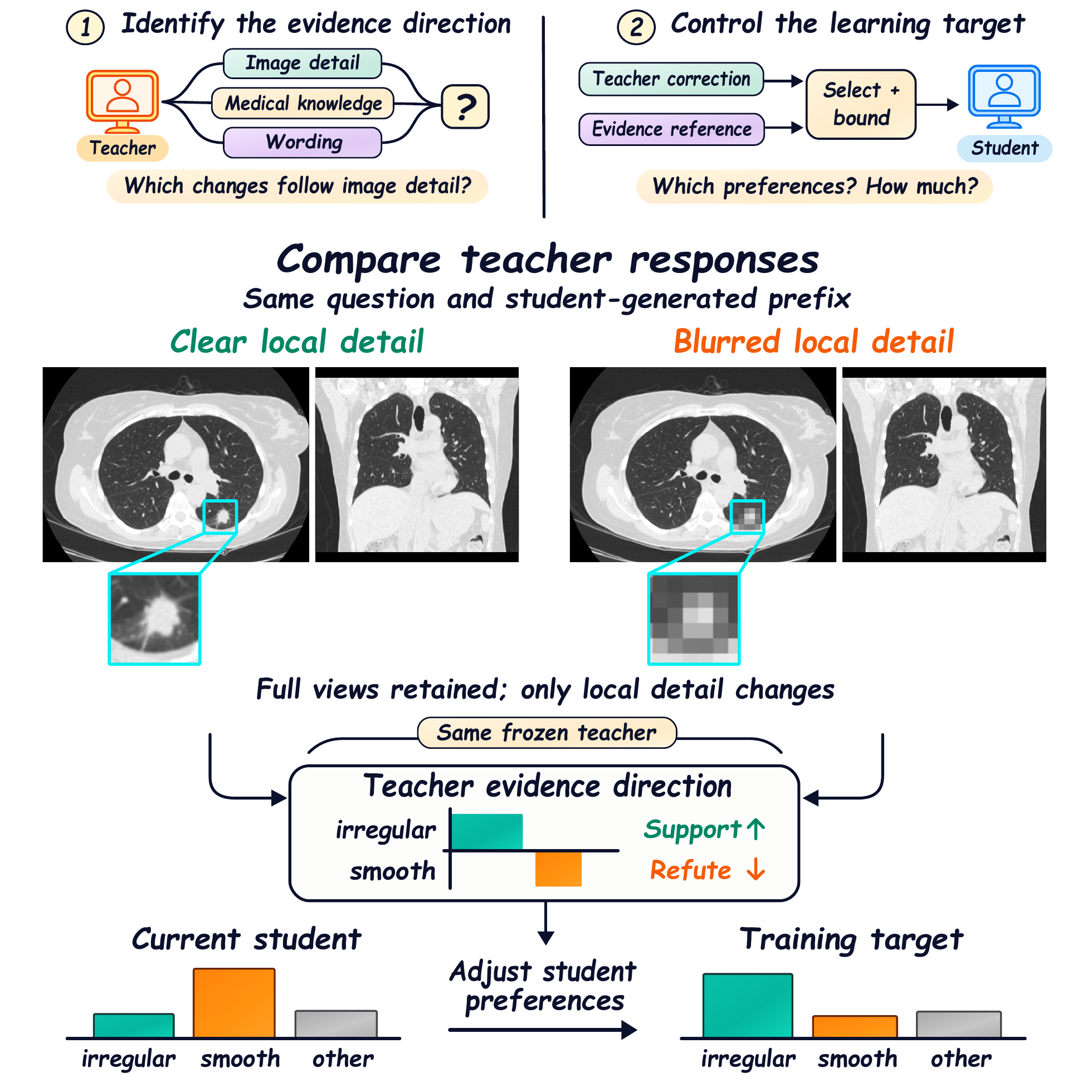}
\caption{\textbf{Teacher predictions reflect visual evidence and other influences.} Comparing predictions before and after degrading local image detail shows how that detail changes the teacher's token preferences. This evidence direction guides the correction to the student's predictions. Preference bars are illustrative.}
\label{fig:motivation}
\end{figure}

\section{Introduction}
\label{sec:intro}
Medical vision-language models are expected to answer questions using relevant findings in medical images~\cite{tu2023generalist,saab2024gemini,sellergren2025medgemma,sellergren2026medgemma15,yao2026medthink}. Improving this ability requires training signals that connect a model's choices to the image details that support them. On-policy distillation (OPD) supplies teacher feedback along responses generated by the student itself~\cite{agarwal2024gkd}. This makes supervision available at the decisions the student encounters, but leaves open which teacher-proposed changes should guide learning.

A teacher's prediction can reflect visual recognition, medical knowledge, answer priors, and preferences for wording~\cite{yoon2026decomposed,wang2026medqamm,xue2026fpopd}. These influences can all contribute to the difference between teacher and student predictions. For a question about a lesion boundary, a useful visual correction could increase preference for ``irregular'' relative to ``smooth''. Other differences can reflect the choice of wording. Our goal is to use image-conditioned feedback to select and control corrections associated with the visual detail under consideration.

The first challenge is to identify an evidence-related reference direction (Fig.~\ref{fig:motivation}, top left). We compare the same teacher's predictions when selected local detail is clear or degraded, keeping the question and student-generated prefix fixed. Keeping surrounding anatomy and unaffected companion views available lets a local finding be interpreted through its location and relation to the rest of the case. The matched comparison supplies a signed reference for how the teacher's relative token preferences respond to the intervention.

The second challenge is to construct a controlled learning target (Fig.~\ref{fig:motivation}, top right): which candidate-token preferences should change, and by how much? The visual contrast describes how image detail changes the teacher's preferences. The teacher--student difference describes the correction requested by direct matching on shared full-field inputs. We use their agreement to set the correction budget and allocate it across signed support and refutation branches.

\begin{figure*}[!t]
\centering
\includegraphics[width=\textwidth]{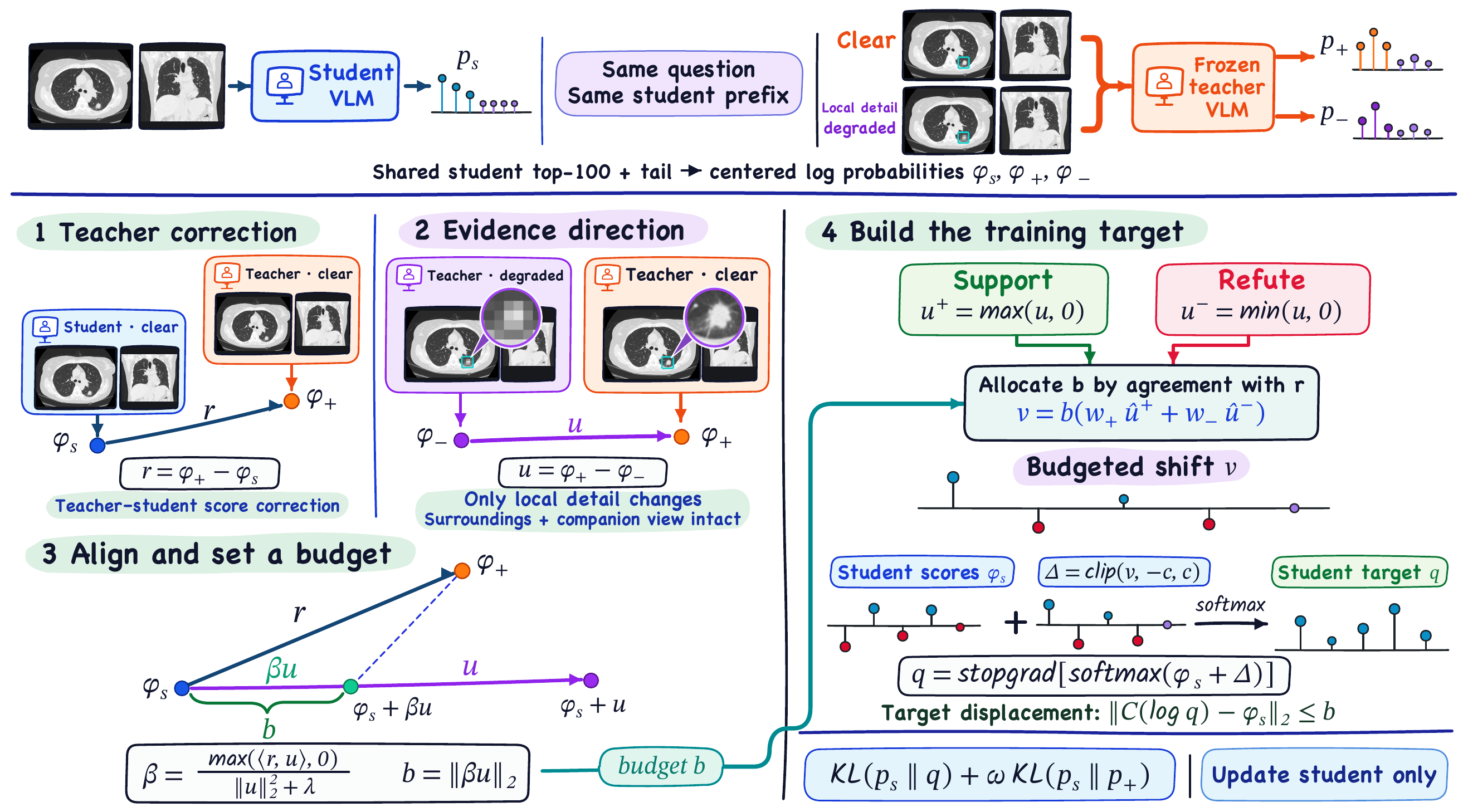}
\caption{\textbf{Overview of \method{}.} Student and teacher predict the next token using the same question and student-generated prefix. \textbf{(1) Teacher correction.} On clear full images, their centered log-score difference $r=\phi_+-\phi_s$ gives the change requested by direct teacher matching. \textbf{(2) Evidence direction.} The teacher also sees images with local detail degraded, while surrounding anatomy and unaffected companion views remain unchanged. The change in teacher scores $u=\phi_+-\phi_-$ captures the effect of that detail. \textbf{(3) Align and set a budget.} We fit a nonnegative multiple of $u$ to $r$; the length of this fitted correction sets budget $b$. \textbf{(4) Build the training target.} We allocate the budget between support (raising scores) and refutation (lowering scores), based on each branch's agreement with $r$. We clip these changes and add them to the student's scores to form target $q$. The change in centered log scores has norm at most $b$. We train only the student, using reverse KL to match $q$ and a weak additional term to match the clear teacher. Score sketches are illustrative.}
\label{fig:method}
\end{figure*}

To address these challenges, we introduce Visual Evidence Direction-driven On-Policy Distillation (VED-OPD). To make supervision selection explicit, we propose a unified target-space framework that distinguishes the signals we choose from the effective target that the combined training objective asks the student to learn~\cite{aitchison1982statistical}. At each student-generated prefix, a frozen teacher compares clear and locally degraded views of the same case. The contrast defines the visual evidence direction while retaining the surrounding anatomy and unaffected companion views. Its agreement with the teacher--student correction sets a budget, which is distributed across support and refutation to reconstruct a bounded visual target (Fig.~\ref{fig:method}). The student learns from this target with a weak clear-teacher anchor. Our analysis characterizes how these two sources of supervision combine into an effective learning target and bounds its displacement from the student. At inference, the student uses ordinary full images.

We evaluate VED-OPD on the held-out test split of the training-source benchmark, where our 4B student reaches 45.56\% accuracy, exceeding direct OPD by 5.00 percentage points and the strongest reported directed-distillation baseline by 3.34 points. It also outperforms several substantially larger open-weight models as well as closed-source models. VED-OPD also generalizes to medical visual reasoning benchmarks unseen during task-specific training, improving over Base by 2.64--10.00 points and VAD by 3.08--7.66 points. These results support using visual evidence to guide supervision, with gains that extend beyond the training-source benchmark to unseen medical reasoning tasks.

To better understand these gains, we first analyze how the visual evidence direction shapes the supervision provided to the student. At fixed student prefixes, we follow the teacher correction through alignment and budgeted target construction. Alignment places greater emphasis on clinical descriptions, and this enrichment remains after the correction is bounded. This connects the image comparison to the content the student is actually asked to learn: the visual reference changes which teacher preferences are emphasized, rather than simply increasing the amount of teacher imitation. We then examine whether this emphasis is reflected in how the student answers. Changing option order while retaining the same images and question tests whether correctness survives changes in answer presentation; VED-OPD maintains correct answers across more orders and shows weaker measured short-option preferences. Removing images while holding the question and options fixed asks the complementary question of whether visual input contributes to those answers; its positive contribution across the tested cohorts links performance to information available in the images. Finally, auditing correct-answer rationales asks whether successful decisions are accompanied by relevant, image-consistent descriptions. VED-OPD combines the highest observed key-finding coverage with fewer visual conflicts than VAD. Together, these analyses trace a coherent connection from clinically focused supervision to answers that are more stable across presentation changes, benefit from image input, and communicate the relevant findings. They offer complementary evidence for understanding the performance gains without treating any single diagnostic as a complete causal explanation.

Contributions:
\begin{itemize}
\item A unified target-space formulation that separates supervision selection from target matching and characterizes the effective target and displacement bound of the complete VED-OPD objective.
\item A medical instantiation, VED-OPD, that preserves anatomical and multi-view context while using a visual evidence direction to select signed corrections and control their magnitude.
\item A comprehensive empirical study that evaluates generalization to unseen medical visual reasoning benchmarks and connects target content, answer stability, image contribution, and rationale evidence.
\end{itemize}

\section{Related Work}
\label{sec:related}
\paragraph{Medical visual reasoning.}
Medical multimodal pretraining and instruction tuning develop models that combine image observations with medical knowledge~\cite{li2023llavamed,moor2023medflamingo,tu2023generalist,saab2024gemini,sellergren2025medgemma,sellergren2026medgemma15}. Benchmarks test expert-level questions and reasoning across multiple images~\cite{yao2026medthink,zuo2025medxpert}. Reinforcement learning and tool-assisted inspection provide ways to improve these skills after pretraining~\cite{pan2025medvlmr1,lu2026medvistagym}.

\paragraph{On-policy distillation.}
OPD provides teacher supervision along student-generated responses~\cite{agarwal2024gkd}. Medical variants use evidence-aware feedback, visually enriched reasoning, and guidance filtered by quality~\cite{qian2026medopd,zhang2026opvd,yang2026kepo}. At each student-generated prefix, \method{} builds a target for the student's relative token preferences from a matched comparison of teacher predictions.

\paragraph{Visual evidence for supervision.}
Regional inputs and additional visual cues provide fine-grained detail during training~\cite{yuan2026visionopd,tian2026vicur,wei2026zooming}. Comparing predictions on original and modified images can identify feedback that depends on visual evidence~\cite{qian2026medopd,liu2026vaopd,sun2026vzero} or supervise evidence dependence directly~\cite{lan2026ecdd,liu2026sopd,wang2026cvopd}. Vision-OPD uses a crop-conditioned teacher~\cite{yuan2026visionopd}. EAD constructs its reference using the current student on original and masked full images, while retaining the crop-conditioned teacher target~\cite{hu2026ead}. \method{} computes both the evidence direction and teacher correction using full-field case images, preserving surrounding anatomy and unaffected companion views.

\paragraph{Direction and target control.}
A centered log-ratio view separates target construction from the divergence used to match it. Evidence-aligned weighting, gradient steering, Fisher-projected distillation, and anchored residual guidance select or constrain the corrections a student learns~\cite{hu2026ead,yoon2026decomposed,xue2026fpopd,zhang2026anchored}. VAD reconstructs a student-centered target from clear and degraded teacher crops~\cite{zhang2026vad}. \method{} constructs the evidence reference from matched full-field medical views and characterizes the effective target of the complete training objective. Agreement with the teacher--student difference sets the correction budget. The support and refutation branches allocate this budget to strengthen or weaken token preferences relative to the student's current distribution.

\section{\method}
\label{sec:method}
\method{} builds a learning target at each step of a student-generated response. Figure~\ref{fig:method} shows how we measure the teacher's response to visual detail, set the correction size, and adjust the student's current predictions.

\subsection{Identify the Evidence Direction}
\label{sec:views}
The student generates responses from clear, unmarked, full-field case images. At each sampled prefix, the same frozen teacher scores two views of the case with the same question and student prefix. For image $I_j$, let $M_j$ mark the union of the annotated regions and let $D$ downsample and restore the image. The regional comparison uses
\begin{equation}
I_j^+=I_j,\qquad
I_j^-=(1-M_j)\odot I_j+M_j\odot D(I_j).
\label{eq:views}
\end{equation}
This reduces fine detail inside the annotated regions and preserves the original pixels elsewhere. Unannotated companion views have $M_j=0$ and remain clear.

We represent all three predictions on the same candidate tokens, combine the remaining vocabulary into one tail category, and subtract each prediction's mean log probability to obtain centered log scores~\cite{aitchison1982statistical}. Let $\phi_+$ and $\phi_-$ be the clear and degraded teacher scores, and $\phi_s$ the student scores. The two comparisons give
\begin{equation}
\underbrace{u=\phi_+-\phi_-}_{\text{evidence direction}},\qquad
\underbrace{r=\phi_+-\phi_s}_{\text{teacher correction}}.
\label{eq:directions}
\end{equation}
For a lesion margin, $u_i-u_j$ measures how clear detail changes the teacher's preference for one description over another, such as irregular over smooth. The correction $r$ compares teacher and student on the same full-field inputs; $u$ measures the effect of local detail within the case.

\subsection{Set the Correction Budget}
\label{sec:target}
Following VAD~\cite{zhang2026vad}, we fit a nonnegative multiple of $u$ to the teacher correction $r$ and use its length as the budget:
\begin{equation}
\beta=\frac{\max(\langle r,u\rangle,0)}{\|u\|_2^2+\lambda},
\qquad b=\|\beta u\|_2.
\label{eq:budget}
\end{equation}
The inner product measures agreement between the two directions; nonpositive agreement gives a zero budget. The ridge term $\lambda$ stabilizes the fit when the evidence direction is small. By Cauchy--Schwarz, $b\leq\|r\|_2$.

\subsection{Build and Distill the Student Target}
\label{sec:objective}
The positive and negative parts of $u$ define support and refutation branches: tokens whose centered scores rise or fall with clear detail. Let $\hat u^\pm$ denote the two branches normalized to have norm at most one. Their positive agreement with $r$ sets the shares $w_+$ and $w_-$. We normalize the shares to sum to at most one and cap the support share. The signed shift is
\begin{equation}
v=b\bigl(w_+\hat u^+ + w_-\hat u^-\bigr).
\label{eq:shift}
\end{equation}
The weights control the strength of each branch. We clip each entry of $v$ to the interval from $-c$ to $c$ and add the shift to the student scores:
\begin{equation}
\Delta=\clip(v,-c,c),\qquad
q=\operatorname{softmax}(\phi_s+\Delta).
\label{eq:target}
\end{equation}
For each candidate pair $(i,j)$, the target requests a change of $\Delta_i-\Delta_j$ in the student's log-odds of $i$ over $j$.

\paragraph{The target stays within budget.}
Let $C$ subtract the mean across categories. The softmax normalizer cancels under centering, so $C(\log q)-\phi_s=C(\Delta)$. Neither centering nor clipping increases the norm. The triangle inequality gives $\|v\|_2\leq b(w_++w_-)\leq b$. Thus
\begin{equation}
\bigl\|C(\log q)-\phi_s\bigr\|_2
\leq\|\Delta\|_2\leq\|v\|_2\leq b.
\label{eq:target_bound}
\end{equation}

At each prefix, we train the student to match the visual target with reverse KL. A weak anchor term also encourages matching the clear teacher:
\begin{equation}
\ell_t=\KL(p_{s,t}\|q_t)+\omega_t\KL(p_{s,t}\|p_{+,t}).
\label{eq:loss}
\end{equation}
Here $p_{s,t}$ and $p_{+,t}$ are the student and clear teacher distributions over the shared categories. We hold the target and anchor weight fixed when computing gradients. Our target-space analysis identifies the effective target of this anchored objective and bounds its centered-log displacement from the pre-update student by the clear-teacher--student discrepancy. Appendix~\ref*{app:method} provides the formulation, proofs, and complete algorithm. At inference, the trained student answers from ordinary full-field images.

\section{Experimental Setup}
\label{sec:setup}
\label{sec:experiments}
\label{sec:protocol}

\begin{table}[!ht]
\centering
\caption{\textbf{Accuracy on the held-out MedThinkVQA test split}. The upper blocks list zero-shot references, including results from the benchmark paper~\cite{yao2026medthink}. The lower block compares Qwen3.5-4B students trained on MedThinkVQA. \method{} reaches 45.56\%, 1.67 percentage points above \mbox{Med-R1}.}
\label{tab:medthink_rank}
\begingroup
\definecolor{vedaccent}{HTML}{235A52}
\definecolor{vedpaper}{HTML}{E0F0EB}
\definecolor{vedgroup}{HTML}{F1F5F4}
\definecolor{sftband}{HTML}{F7EAF0}
\definecolor{rewardband}{HTML}{FCF1DB}
\definecolor{undirectedband}{HTML}{E8EFFA}
\definecolor{directedband}{HTML}{E7F3E9}
\definecolor{vedmuted}{HTML}{3D575A}
\fontsize{9}{10.7}\selectfont
\setlength{\tabcolsep}{1.5pt}
\renewcommand{\arraystretch}{1.17}
\setlength{\aboverulesep}{2pt}
\setlength{\belowrulesep}{2pt}
\begin{tabular}{
>{\raggedright\arraybackslash}p{\dimexpr.68\columnwidth-2\tabcolsep\relax}
>{\raggedleft\arraybackslash}p{\dimexpr.151\columnwidth-2\tabcolsep\relax}
>{\raggedleft\arraybackslash}p{\dimexpr.169\columnwidth-2\tabcolsep\relax}}
\toprule
\sffamily\bfseries Model / method & \sffamily\bfseries Params & \sffamily\bfseries Acc. (\%) \\
\midrule
\rowcolor{vedgroup}
\multicolumn{3}{c}{\sffamily\bfseries\textcolor{vedmuted}{Closed-source zero-shot}} \\
GPT-5.1 & --- & 43.47 \\
GPT-5.4 mini & --- & 38.64 \\
Gemini 2.5 Flash~\cite{yao2026medthink} & --- & 42.64 \\
Grok 4.3 & --- & 34.72 \\
\addlinespace[2pt]
\rowcolor{vedgroup}
\multicolumn{3}{c}{\sffamily\bfseries\textcolor{vedmuted}{Open-weight zero-shot}} \\
Qwen3.5-397B-A17B FP8 & 397B & \underline{45.69} \\
Qwen3.5-122B-A10B & 122B & 45.28 \\
Qwen3-VL-235B-A22B FP8 & 235B & 35.28 \\
Qwen2.5-VL-72B & 72B & 40.00 \\
InternVL3.5-38B & 38B & 40.69 \\
Qwen3.5-4B (Student) & 4B & 36.94 \\
Qwen3.5-27B (Teacher) & 27B & 44.58 \\
\addlinespace[2pt]
\rowcolor{vedgroup}
\multicolumn{3}{c}{\sffamily\bfseries\textcolor{vedmuted}{Qwen3.5-based post-training (4B)}} \\
\rowcolor{sftband}
SFT & 4B & 42.22 \\
\addlinespace[1pt]
\rowcolor{rewardband}
GRPO~\cite{shao2024deepseekmath} & 4B & 38.06 \\
\rowcolor{rewardband}
Med-R1~\cite{lai2026medr1} & 4B & 43.89 \\
\addlinespace[1pt]
\rowcolor{undirectedband}
Standard OPD~\cite{agarwal2024gkd} & 4B & 40.56 \\
\rowcolor{undirectedband}
Vision-OPD~\cite{yuan2026visionopd} & 4B & 34.31 \\
\rowcolor{undirectedband}
VA-OPD~\cite{liu2026vaopd} & 4B & 40.69 \\
\rowcolor{undirectedband}
Med-OPD~\cite{qian2026medopd} & 4B & 39.31 \\
\rowcolor{undirectedband}
V-Zero~\cite{sun2026vzero} & 4B & 41.39 \\
\addlinespace[1pt]
\rowcolor{directedband}
Decomposed OPD~\cite{yoon2026decomposed} & 4B & 40.28 \\
\rowcolor{directedband}
VAD~\cite{zhang2026vad} & 4B & 42.22 \\
\rowcolor{vedpaper}
\textbf{\textcolor{vedaccent}{\method{}}} & 4B & \textbf{\textcolor{vedaccent}{45.56}} \\
\bottomrule
\end{tabular}
\endgroup
\end{table}

\begin{table}[!ht]
\centering
\caption{\textbf{Accuracy (\%) on four datasets not used for task-specific training.} Models trained on MedThinkVQA use greedy decoding. We round the mean correct count before computing Base accuracy. \method{} improves on Base and VAD across all four datasets.}
\label{tab:matched_baselines}
\begingroup
\definecolor{vedaccent}{HTML}{235A52}
\definecolor{vedpaper}{HTML}{D8ECE1}
\definecolor{sftband}{HTML}{F7EAF0}
\definecolor{rewardband}{HTML}{FCF1DB}
\definecolor{undirectedband}{HTML}{E8EFFA}
\definecolor{directedband}{HTML}{E7F3E9}
\definecolor{sftbandhead}{HTML}{F2DEE7}
\definecolor{rewardbandhead}{HTML}{F8EDCE}
\definecolor{undirectedbandhead}{HTML}{DFE9F7}
\definecolor{directedbandhead}{HTML}{DEEDE2}
\definecolor{vedmuted}{HTML}{3D575A}
\fontsize{9}{10.7}\selectfont
\setlength{\tabcolsep}{1pt}
\renewcommand{\arraystretch}{1.15}
\begin{tabular}{
>{\raggedright\arraybackslash}m{\dimexpr.39\columnwidth-2\tabcolsep\relax}
>{\centering\arraybackslash}m{\dimexpr.17\columnwidth-2\tabcolsep\relax}
>{\centering\arraybackslash}m{\dimexpr.165\columnwidth-2\tabcolsep\relax}
>{\centering\arraybackslash}m{\dimexpr.15\columnwidth-2\tabcolsep\relax}
>{\centering\arraybackslash}m{\dimexpr.125\columnwidth-2\tabcolsep\relax}}
\toprule
\textbf{Method} &
{\fontsize{7.5}{9}\selectfont\shortstack{\textbf{ChestAgent}\\\textbf{Bench}}} &
{\fontsize{7.5}{9}\selectfont\shortstack{\textbf{PMC-VQA}}} &
{\fontsize{7.5}{9}\selectfont\shortstack{\textbf{MedXpert}\\\textbf{QA-MM}}} &
{\fontsize{7.5}{9}\selectfont\shortstack{\textbf{RadFig-}\\\textbf{VQA}}} \\
\midrule
Qwen3.5-4B (Base) & 53.75 & 48.01 & 30.63 & 68.06 \\
\addlinespace[1.5pt]
\rowcolor{sftbandhead}
\multicolumn{5}{c}{\sffamily\bfseries\color{vedmuted} Option labels} \\
\rowcolor{sftband}
SFT & 49.38 & 35.94 & 26.13 & 55.51 \\
\addlinespace[1.5pt]
\rowcolor{rewardbandhead}
\multicolumn{5}{c}{\sffamily\bfseries\color{vedmuted} Outcome reward} \\
\rowcolor{rewardband}
GRPO~\cite{shao2024deepseekmath} & 55.00 & 44.33 & 30.18 & 58.15 \\
\rowcolor{rewardband}
Med-R1~\cite{lai2026medr1} & 51.25 & 39.47 & 25.68 & 58.59 \\
\addlinespace[1.5pt]
\rowcolor{undirectedbandhead}
\multicolumn{5}{c}{\sffamily\bfseries\color{vedmuted} Undirected OPD} \\
\rowcolor{undirectedband}
Standard OPD~\cite{agarwal2024gkd} & 54.38 & 50.37 & 34.23 & 70.48 \\
\rowcolor{undirectedband}
Vision-OPD~\cite{yuan2026visionopd} & 57.50 & 50.07 & 35.59 & 67.40 \\
\rowcolor{undirectedband}
VA-OPD~\cite{liu2026vaopd} & 55.00 & 50.37 & 29.28 & 66.96 \\
\rowcolor{undirectedband}
Med-OPD~\cite{qian2026medopd} & 49.38 & 41.53 & 31.08 & 63.88 \\
\rowcolor{undirectedband}
V-Zero~\cite{sun2026vzero} & 58.13 & 45.95 & 33.33 & 63.88 \\
\addlinespace[1.5pt]
\rowcolor{directedbandhead}
\multicolumn{5}{c}{\sffamily\bfseries\color{vedmuted} Directed OPD} \\
\rowcolor{directedband}
Decomposed OPD~\cite{yoon2026decomposed} & 56.88 & 46.54 & 30.63 & 67.18 \\
\rowcolor{directedband}
VAD~\cite{zhang2026vad} & 58.13 & 44.18 & 32.43 & 67.62 \\
\rowcolor{vedpaper}
\textbf{\textcolor{vedaccent}{\method{}}} & \textbf{\textcolor{vedaccent}{63.75}} & \textbf{\textcolor{vedaccent}{51.84}} & \textbf{\textcolor{vedaccent}{38.74}} & \textbf{\textcolor{vedaccent}{70.70}} \\
\bottomrule
\end{tabular}
\endgroup
\end{table}

\paragraph{Models and training.}
We train Qwen3.5-4B students~\cite{qwen2026models} on the MedThinkVQA training split~\cite{yao2026medthink} and reproduce the baselines on this backbone using their respective objectives and training recipes. Comparisons cover answer-only SFT, outcome-reward learning, teacher imitation, and visually directed distillation, including VAD. Distillation uses a frozen Qwen3.5-27B teacher; Vision-OPD retains its 4B EMA self-teacher. The \method{} loss applies to student-generated response tokens, including explanations. Training regions are annotated automatically by GPT-6.1 Sol~\cite{openai_gpt61sol} using case images, source clinical context, and reference answers.

\paragraph{Evaluation cohorts.}
We evaluate on the held-out MedThinkVQA test split (720 questions, Table~\ref{tab:medthink_rank}) and on four datasets not used for task-specific training (Table~\ref{tab:matched_baselines}). We select radiology diagnosis questions from \mbox{ChestAgentBench}~\cite{fallahpour2025medrax}, PMC-VQA~\cite{zhang2024pmcvqa}, and MedXpertQA-MM~\cite{zuo2025medxpert} based on question intent and the original images. In PMC-VQA, we retain questions with CT or MRI images. For RadFig-VQA~\cite{yamagishi2026radfig}, we infer a test set from the complement of its published training split, excluding overlapping images. Students receive ordinary full-field images at inference. Accuracy counts all questions, with unparsed answers scored incorrect.

\paragraph{Evidence-oriented evaluation.}
At fixed student-generated prefixes, we examine how alignment with visual evidence changes teacher corrections and the final learning target. Five cyclic option orders test accuracy across answer positions and preferences for answer cues; paired image removal measures the contribution of visual input. A method-blinded automatic audit of correct-answer rationales measures key-finding coverage and conflicts with image evidence. Training recipes, cohort construction, and evaluation protocols appear in Appendix~\ref*{app:setup}; diagnostic details and training-view ablations appear in Appendix~\ref*{app:results}.

\begin{figure*}[!ht]
\centering
\includegraphics[width=\textwidth]{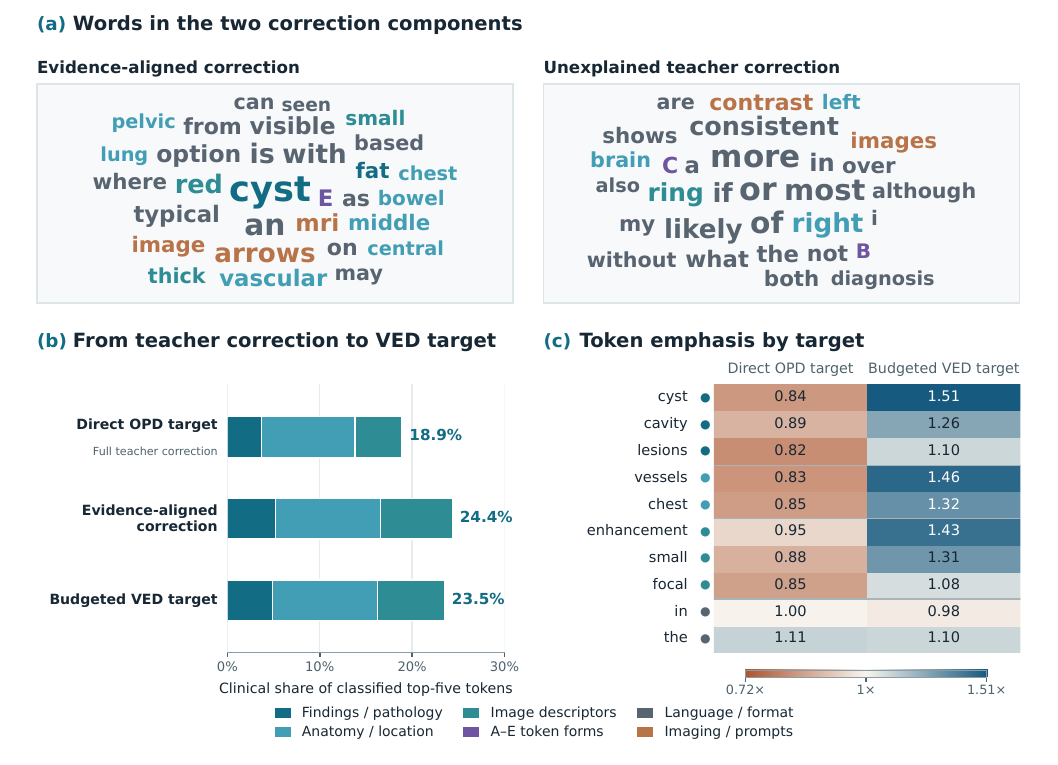}
\caption{\textbf{Selecting and bounding corrections preserves emphasis on clinical tokens.} (a) Clinical tokens stand out in the evidence-aligned correction. (b) Their share among categorized top-five tokens rises after alignment and remains higher in the final target. (c) Selected clinical tokens receive larger relative corrections than under direct OPD. The top-five tokens have the largest absolute centered log-score changes among the 100 candidates at each prefix. Clinical categories comprise findings/pathology, anatomy/location, and image descriptors.}
\label{fig:token_corrections}
\end{figure*}

\section{Results}
\label{sec:results}
We examine answer accuracy alongside the corrections used for training, the model's responses to answer cues and images, and the visual findings reported in its rationales.

\subsection{Answer Accuracy and External Generalization}
\label{sec:mainresults}
\paragraph{Held-out MedThinkVQA.}
Our 4B student reaches 45.56\% on the held-out test split of the training benchmark (Table~\ref{tab:medthink_rank}). It gains 5.00 percentage points over Standard OPD and 3.34 over VAD, the strongest directed distillation baseline on this split. It exceeds the zero-shot scores of several larger open-weight models and all listed closed-source models. Gains use the displayed accuracies.

\paragraph{Generalization to four external datasets.}
\method{} gains 2.64--10.00 percentage points over the unadapted 4B student and 3.08--7.66 over VAD, the closest baseline in target construction (Table~\ref{tab:matched_baselines}). The gains over Base and VAD peak on \mbox{ChestAgentBench} and PMC-VQA, respectively. Answer-only SFT improves on Base on the held-out split (42.22\% versus 36.94\%) and trails Base on all four external datasets. Standard OPD improves on Base across all four, and \method{} improves further on each, with the largest gain on \mbox{ChestAgentBench} (63.75\% versus 54.38\%). VAD compares clear and degraded crops. \method{} changes local detail within full images, preserving surrounding anatomy and unaffected companion views.

\subsection{How Visual Evidence Reshapes the Learning Target}
\label{sec:token_corrections}
The visual reference changes which token scores are corrected most in the learning target. Figure~\ref{fig:token_corrections} compares direct OPD, its evidence-aligned component, and the final budgeted target using the same student distributions and fixed prefixes (Appendix~\ref*{app:results}).

The aligned component emphasizes clinical tokens such as \emph{cyst} and \emph{vascular}, while words such as \emph{likely} and \emph{although} stand out in the remainder. At each prefix, we select the five largest absolute changes in centered log scores. Among token occurrences assigned a category in these top-five sets, clinical terms account for 18.9\% under direct OPD and 24.4\% in the evidence-aligned component. After the budget is allocated between support and refutation and the shifts are clipped, the final \method{} target retains a 23.5\% clinical share, 4.6 percentage points above direct OPD. The target therefore preserves the greater emphasis on clinical tokens after the correction size is controlled.

All eight selected clinical tokens in Fig.~\ref{fig:token_corrections}(c), spanning findings, anatomy, and image descriptors, move from below to above their target's mean absolute change in centered log scores. Relative emphasis on \emph{cyst}, for example, rises from $0.84\times$ to $1.51\times$. Each value is normalized by its own target's mean absolute change. The displayed function words, \emph{in} and \emph{the}, change little on this scale. These examples and the aggregate clinical share show that evidence alignment gives clinical tokens larger corrections relative to other tokens.

\begin{figure*}[!t]
\centering
\includegraphics[width=\textwidth]{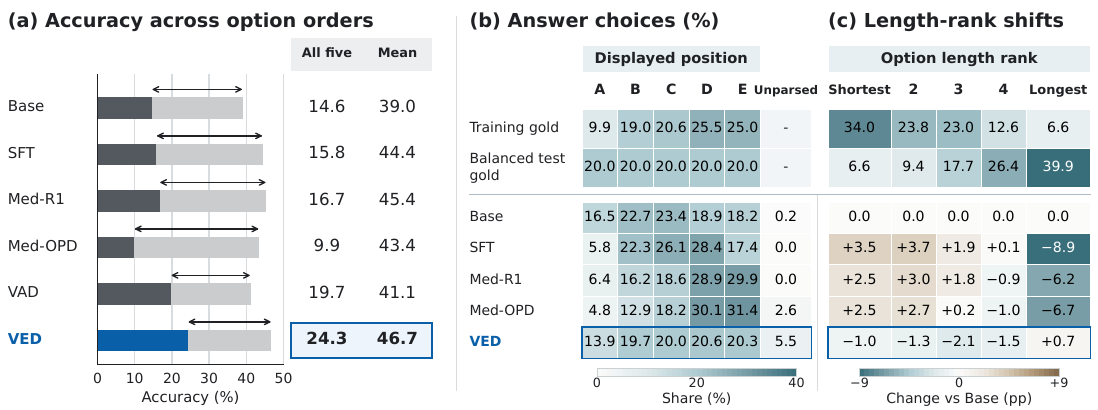}
\caption{\textbf{Higher accuracy across orders accompanies weaker answer-cue preferences.} (a) VED leads in mean and all-five accuracy, with a larger margin over SFT on all-five accuracy. (b) SFT rarely selects A; VED's D/E share is close to the gold-answer share in the balanced test layouts. (c) SFT shifts most toward the two shortest options favored in training, whereas VED selects them less often than Base.}
\label{fig:option_order}
\end{figure*}

\subsection{Accuracy Across Option Orders and Answer Cues}
\label{sec:option_cues}
\method{} answers more questions correctly across all option orders. Figure~\ref{fig:option_order} holds the images, question, and option wording fixed while placing the gold answer once at each of five positions. Mean accuracy averages performance across layouts; all-five accuracy requires a correct answer in every layout.

SFT raises mean accuracy from Base's 39.03\% to 44.39\%, while the all-five correct count rises by only nine questions, from 105 to 114 (14.58\% to 15.83\%). \method{} reaches 46.72\% mean accuracy and 24.31\% all-five accuracy (175/720). Its advantage over SFT grows from 2.33 points in mean accuracy to 8.47 points in all-five accuracy; VAD reaches 19.72\% all-five accuracy. Together with SFT's lower external accuracy (Table~\ref{tab:matched_baselines}), this shows that \method{}'s gains extend across both option orders and external cohorts.

The gold answer is at D/E in 50.49\% of training questions, versus 40.00\% in the balanced test layouts. Med-R1 and Med-OPD select D/E in 58.81\% and 61.58\% of responses; \method{} selects them in 40.89\% (5.47\% unparsed). SFT selects D/E in 45.83\% and A in only 5.75\%. The two shortest options contain 57.80\% of training gold answers but 15.97\% of test gold answers. Relative to Base, their selection share rises by 7.24 points for SFT, 5.54 for Med-R1, and 5.25 for Med-OPD, while falling by 2.31 points for \method{}. The shift toward shorter answers spans supervised, reward-based, and distillation baselines. \method{} combines higher accuracy across orders with weaker preferences for these answer cues. We next test the contribution of visual input by removing images.

\subsection{Contribution of Visual Inputs}
\label{sec:visual_inputs}
\begin{figure}[!htbp]
\centering
\includegraphics[width=\columnwidth]{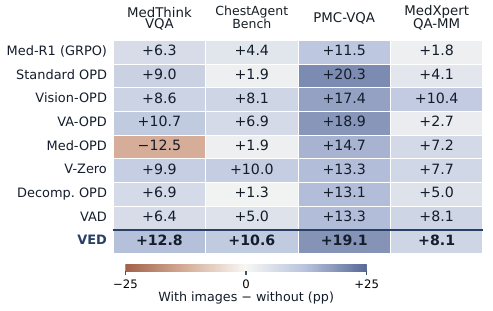}
\caption{\textbf{Medical images contribute to correct answers.} Full-image minus image-free accuracy is positive for \method{} across the four cohorts, complementing the option-order test that holds images fixed.}
\label{fig:visual_dependency}
\end{figure}

Images make a positive contribution to \method{}'s accuracy across all four cohorts in Fig.~\ref{fig:visual_dependency}. Whereas the option-order test changes answer presentation with images held fixed, this test removes the images with the question and options held fixed. Each comparison retains the same checkpoint and scoring protocol. The cohorts comprise MedThinkVQA, \mbox{ChestAgentBench}, PMC-VQA, and MedXpertQA-MM.

The image contribution ranges from 8.1 to 19.1 percentage points, with all four 95\% intervals above zero. \method{} matches or exceeds VAD's image contribution in every cohort: three gains are larger, while both methods gain 8.1 points on MedXpertQA-MM. On PMC-VQA, accuracy rises from 32.70\% without images to 51.84\% with them. \mbox{ChestAgentBench} makes this relationship particularly clear: \method{} and VAD both reach 53.13\% without images, but reach 63.75\% and 58.13\%, respectively, when images are available. Together with Table~\ref{tab:matched_baselines}, these comparisons connect external performance to substantial use of visual input.

Together, the option-order and image-removal tests show accuracy across changing answer positions and gains from medical images. Image-present evaluations use ordinary full images, as do the student and clear teacher during training. The rationale audit next examines whether correct answers describe the relevant visual findings.

\subsection{Visual Evidence in Generated Rationales}
\label{sec:visual_rationales}
\begin{figure}[!htbp]
\centering
\includegraphics[width=\columnwidth]{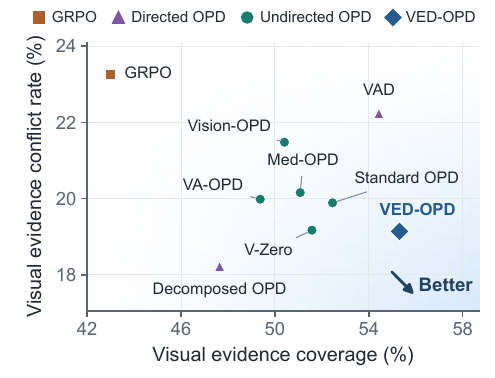}
\caption{\textbf{Coverage and conflict in correct MedThinkVQA rationales.} Each point uses that checkpoint's eligible correct-answer rationales. Coverage averages the fraction of key findings accurately reported in each rationale. Conflict is the fraction of all visual assertions across these rationales that contradict the image evidence.}
\label{fig:rationale_error_analysis}
\end{figure}

We assess the visual findings described in correct-answer rationales using two measures: coverage of relevant findings and conflict between visual assertions and image evidence (Fig.~\ref{fig:rationale_error_analysis}). A Sol High judge, blinded to the method, scores each checkpoint's eligible correct rationales using original images and reference evidence (Appendix~\ref*{app:results}).

\method{} has the highest observed coverage (55.31\%) with 19.14\% conflict, compared with 42.99\% and 23.26\% for GRPO, and 54.43\% and 22.23\% for VAD. Decomposed OPD has the lowest conflict (18.22\%) with lower coverage (47.64\%). These measures distinguish completeness from consistency with image evidence: Decomposed OPD has a lower conflict rate but covers a smaller fraction of key findings, while VAD approaches \method{}'s coverage with a higher conflict rate. \method{} combines broad coverage with lower conflict than VAD and GRPO on the audited correct responses. The target and rationale analyses thus connect the emphasis on clinical tokens during training to the findings described in correct answers.

\section{Discussion}
\label{sec:discussion}

The results link VED-OPD's performance gains to complementary aspects of evidence-directed learning. Improvements on the training-source test split and unseen benchmarks establish the outcome (\S\ref{sec:mainresults}); the target analysis shows what supervision accompanies it: visual alignment emphasizes clinical descriptions, and the bounded target retains that emphasis (\S\ref{sec:token_corrections}). Greater correctness across option orders and weaker measured answer cues indicate that the gains are not confined to one answer layout (\S\ref{sec:option_cues}), while image removal identifies a positive contribution from visual input (\S\ref{sec:visual_inputs}). The rationale audit completes this picture by showing broad coverage of relevant findings with fewer conflicts than VAD in correct answers (\S\ref{sec:visual_rationales}). Together, these analyses connect the content selected for learning with more stable decisions, benefit from images, and evidence communicated in explanations, providing a more informative account of the gains than accuracy alone.

This connection returns to our motivation: medical visual reasoning should use the findings that support a clinical answer, not merely reproduce a teacher's preferences. Preserving anatomical and multi-view context serves both comparisons in VED-OPD: the clear--degraded teacher contrast measures the effect of local detail within the same case, while the clear teacher and student share a full-field input, unlike crop-conditioned supervision~\cite{yuan2026visionopd,zhang2026vad}. The evidence being examined and the correction being considered therefore retain a common visual scope. The correction also depends on what the student still needs to learn: even a strong visual contrast produces no visual-target shift when teacher and student agree, and decreasing disagreement tightens the displacement bound. The same finding can thus warrant different corrections at different student prefixes. The unified target-space formulation we introduce in this work makes this selection explicit, separating what supervision to provide from the loss used to learn it. We instantiate this framework for medical visual evidence, linking clinically contextualized signals to corrections responsive to the student's current predictions. Future work will further explore the application of the framework in other settings.

\section*{Limitations}
Our evaluation focuses on benchmark medical visual question answering; open-ended report generation and prospective clinical workflows remain to be studied. The current visual intervention uses annotated image regions; extending it to other modalities or tasks without comparable localized evidence will require appropriate evidence definitions and intervention designs. The automated rationale audit covers eligible correct responses, so broader assessment of explanation quality and clinical usefulness will require expert review.

\section{Conclusion}
\label{sec:conclusion}
We establish a target-space framework for selecting distillation supervision and instantiate it as VED-OPD for medical visual reasoning. By selecting and bounding corrections along a visual evidence direction while preserving clinical context, VED-OPD improves generalization and connects supervision to the image findings students use and communicate.

\section*{LLM Usage Statement}
GPT-6.1 Sol (High) served as an automated judge, scoring key-finding coverage and visual conflicts in rationales from correct MedThinkVQA responses. GPT-6.1 Sol was also used to annotate training image regions from case images, source clinical context, and reference answers. OpenAI Codex assisted with writing code and polishing the manuscript's language.

\clearpage
\appendix
\raggedbottom
\counterwithin{figure}{section}
\counterwithin{table}{section}
\numberwithin{equation}{section}
\renewcommand{\theHfigure}{\thesection.\arabic{figure}}
\renewcommand{\theHtable}{\thesection.\arabic{table}}
\renewcommand{\theHequation}{\thesection.\arabic{equation}}
\section*{Supplementary Material}
\section{Target-Space Analysis and Method Details}
\label{app:method}
\label{app:optimization}
We specify the image views and optimization used in Section~\ref*{sec:method} and derive the bounds for the visual target and the effective target of the anchored loss.

\subsection{Student Trajectories and Teacher Views}
The pre-update student samples responses on the clear, unmarked images. At position $t$, the student and both teacher evaluations receive the same question and sampled prefix $h_t=(x,y_{<t})$.

For each training case, we select up to 20 full-field images, giving priority to views with ROI annotations and filling any remaining slots with companion views. We preserve their relative source order. The student receives the selected images without markings or degradation.

For an image of dimensions $(W,H)$, degradation downsamples to $(\max(1,\operatorname{round}(0.1W)),\max(1,\operatorname{round}(0.1H)))$ with bilinear interpolation and restores the original dimensions with nearest-neighbor interpolation. Let $B_{j,k}$ denote the annotated regions in image $j$ and $M_j=\mathbf{1}[\cdot\in\bigcup_k B_{j,k}]$ their union mask. In the regional condition R, Eq.~\mainequationref{eq:views} replaces pixels inside the union with their degraded counterparts. Pixels between disjoint boxes stay clear, as do unannotated companion images with empty masks. The global condition instead uses $I_j^-=D(I_j)$ on every selected image.

For the 25:75 across-case mixture in Appendix~\ref{app:mixtures}, use a fixed SHA-256 ordering of the unique training case IDs. Assign the first $\operatorname{round}(0.25N)$ of the $N$ cases to regional degradation and the rest to global degradation. Store the assignment before shuffling and padding the training rows. All rollouts from a case use the same assigned teacher views.

\subsection{Shared Probability Coordinates}
Let $P_s$, $P_+$, and $P_-$ be the full-vocabulary next-token distributions of the student, clear teacher, and degraded teacher at the same sampled prefix. The student's 100 highest-probability tokens form $S_t$. For $a\in\{s,+,-\}$, the pooled distribution is
\begin{equation}
p_a(w)=P_a(w)\ (w\in S_t),\qquad
p_a(\mathrm{tail})=1-\sum_{w\in S_t}P_a(w).
\label{eq:support}
\end{equation}
We use the classical centered log-ratio (CLR) coordinates~\cite{aitchison1982statistical}, writing
\begin{equation}
C(z)=z-\operatorname{mean}(z)\mathbf{1},\qquad
\operatorname{clr}(p)=C(\log p).
\end{equation}
At a fixed sampled prefix, write $p$ for $p_s$ when used as the differentiable argument of the loss on these 101 categories. The target uses the detached copy $p_0=\sg(p_s)$, with the same value as $p$ at construction. Let $\phi_s=\operatorname{clr}(p_0)$ and $\phi_\pm=\operatorname{clr}(p_\pm)$. The evidence direction is $u=\phi_+-\phi_-$ and the teacher correction is $r=\phi_+-\phi_s$.

\paragraph{Numerical tail calculation.}
For each model, let $\ell_i=\log P_a(i)$ for $i\in S_t$ and compute
\[
\begin{aligned}
L_a&=\min\!\left\{\operatorname{logsumexp}_{i\in S_t}\ell_i,-10^{-7}\right\},\\
\ell_{\mathrm{tail}}&=\log\bigl(-\operatorname{expm1}(L_a)\bigr).
\end{aligned}
\]
We append $\ell_{\mathrm{tail}}$ to the selected full-vocabulary log probabilities. The clamp protects the calculation when the selected mass rounds to one. If it is active, the appended probabilities can sum to slightly more than one. The CLR inverse and reverse-KL identities below use the normalized distributions in Eq.~\ref{eq:support}.

For any positive distribution $a$ and score vector $z$,
\begin{align}
\operatorname{softmax}(\operatorname{clr}(a))&=a,\notag\\
\operatorname{clr}(\operatorname{softmax}(z))&=C(z).
\label{eq:app_clr_inverse}
\end{align}
Centering $\log\operatorname{softmax}(z)=z-\log(\sum_i e^{z_i})\mathbf{1}$ removes the common normalizer. The identity $\operatorname{clr}(a)_i-\operatorname{clr}(a)_j=\log(a_i/a_j)$ shows that $u_i-u_j$ is the change in the teacher's log-odds of $i$ over $j$ from degraded to clear. Adding the full teacher correction gives $\operatorname{softmax}(\phi_s+r)=p_+$.

\subsection{A Unified Target-Space Formulation}
\label{app:target_space}
To separate target construction from the choice of divergence, write the target as a displacement $a$ from the fixed student reference.
\begin{align}
q_a&=\operatorname{softmax}(\operatorname{clr}(p_0)+a),\notag\\
q_a(i)&=\frac{p_0(i)e^{a_i}}{\sum_j p_0(j)e^{a_j}}.
\label{eq:app_general_target}
\end{align}
Its CLR displacement is $C(a)$.

Teacher imitation sets $a=\operatorname{clr}(p_T)-\operatorname{clr}(p_0)$ and recovers $q_a=p_T$. To transfer a change from $p_A$ to $p_B$, set $a=\alpha[\operatorname{clr}(p_B)-\operatorname{clr}(p_A)]$ with $\alpha\geq0$. Substitution in Eq.~\ref{eq:app_general_target} gives
\begin{equation}
q_a(i)\propto p_0(i)\left(\frac{p_B(i)}{p_A(i)}\right)^\alpha.
\label{eq:app_shift_transfer}
\end{equation}
For \method{}, $p_A=p_-$ and $p_B=p_+$ define $u$. Agreement with $r$, branch allocation, and clipping produce the displacement $\Delta$. Section~\ref{app:effective_target} gives the geometric composition with the clear-teacher anchor.

\subsection{Correction Budget}
The coefficient in Eq.~\mainequationref{eq:budget} solves a scalar ridge problem:
\begin{equation}
\beta=\operatorname*{argmin}_{a\geq0}
\left\{\tfrac12\|r-au\|_2^2+\tfrac{\lambda}{2}a^2\right\},
\qquad \lambda=10^{-3}.
\end{equation}
The unconstrained optimum solves $(\|u\|_2^2+\lambda)a=\langle r,u\rangle$. Projecting it onto the nonnegative half-line gives Eq.~\mainequationref{eq:budget}. Cauchy--Schwarz gives
\begin{equation}
b\leq\frac{\|u\|_2^2}{\|u\|_2^2+\lambda}\|r\|_2\leq\|r\|_2.
\end{equation}

\subsection{Support and Refutation}
Define $u^+=\max(u,0)$ and $u^-=\min(u,0)$ coordinatewise. Their agreement scores and budget shares are
\begin{align}
s_\pm&=\max(\langle r,u^\pm\rangle,0),\\
\pi_\pm&=\frac{s_\pm}{s_++s_-+\eps}.
\end{align}
For Eq.~\mainequationref{eq:shift}, we set $\hat u^\pm=u^\pm/(\|u^\pm\|_2+\eps)$, $w_+=\min(\pi_+,\tau)$, and $w_-=\pi_-$. Here $\tau=0.8$ caps the support share and $\eps=10^{-8}$ stabilizes the normalizations. Any budget removed by the cap stays unallocated. The separate branch weights can change the direction of $v$ relative to $u$.

\subsection{Target Distribution and Loss}
We set $c=20$ in Eq.~\mainequationref{eq:target} and detach $q$. Since $q(i)\propto p_0(i)\exp(\Delta_i)$, the requested change in log-odds between shared categories $i$ and $j$ is
\begin{equation}
\log\frac{q(i)}{q(j)}-\log\frac{p_0(i)}{p_0(j)}
=\Delta_i-\Delta_j.
\label{eq:target_odds}
\end{equation}
Let $d=\operatorname{clr}(q)-\operatorname{clr}(p_0)=C(\Delta)$ by Eq.~\ref{eq:app_clr_inverse}. Centering is an orthogonal projection onto the zero-sum subspace, so $\|C(\Delta)\|_2\leq\|\Delta\|_2$. Clipping toward zero gives $\|\Delta\|_2\leq\|v\|_2$. The triangle inequality, $\|\hat u^\pm\|_2\leq1$, and $w_++w_-\leq1$ give the visual-target bound in Eq.~\mainequationref{eq:target_bound},
\begin{equation}
\|d\|_2\leq\|\Delta\|_2\leq\|v\|_2
\leq b(w_++w_-)\leq b\leq\|r\|_2.
\label{eq:app_visual_bound}
\end{equation}
The clear-teacher anchor uses the norm of the shift before clipping.
\begin{equation}
\rho=\frac{\|v\|_2}{\|r\|_2+\eps},\qquad
\omega=\sg\!\left[0.1\,\clip(1-\rho,0,1)\right].
\label{eq:anchor}
\end{equation}
Equation~\mainequationref{eq:loss} differentiates the student probabilities with the prefix, support, targets, and anchor weight fixed.

\subsection{Effective Target of the Complete Loss}
\label{app:effective_target}
At a fixed prefix on the shared support, the weighted reverse KL has a geometric pool of the visual target and clear teacher as its effective target~\cite{heskes1997logarithmic}.

\paragraph{Proposition (effective target and displacement).}
Hold $p_0,q,p_+$ and $\omega\geq0$ fixed, and define
\begin{align}
\widetilde q(i)&=q(i)^{1/(1+\omega)}p_+(i)^{\omega/(1+\omega)},\\
Z&=\sum_i\widetilde q(i),\qquad q_{\mathrm{eff}}(i)=\frac{\widetilde q(i)}{Z}.
\label{eq:app_effective_target}
\end{align}
For any differentiable student distribution $p$,
\begin{align}
\ell(p)&=\KL(p\|q)+\omega\KL(p\|p_+)\notag\\
&=(1+\omega)\KL(p\|q_{\mathrm{eff}})
 -(1+\omega)\log Z.
\label{eq:app_effective_loss}
\end{align}
Let $d=\operatorname{clr}(q)-\operatorname{clr}(p_0)$ and $r=\operatorname{clr}(p_+)-\operatorname{clr}(p_0)$. Then
\begin{align}
d_{\mathrm{eff}}&:=\operatorname{clr}(q_{\mathrm{eff}})-\operatorname{clr}(p_0)
 =\frac{d+\omega r}{1+\omega},
\label{eq:app_effective_shift}\\
\|d_{\mathrm{eff}}\|_2&\leq\frac{b+\omega\|r\|_2}{1+\omega}
\leq\|r\|_2.
\label{eq:app_effective_bound}
\end{align}

\paragraph{Proof.}
Taking logs gives $\log q_{\mathrm{eff}}(i)=[\log q(i)+\omega\log p_+(i)]/(1+\omega)-\log Z$. Substitution into reverse KL, using $\sum_i p(i)=1$, gives Eq.~\ref{eq:app_effective_loss}. Centering removes $\log Z$ and gives Eq.~\ref{eq:app_effective_shift} after subtracting $\operatorname{clr}(p_0)$. The triangle inequality and $\|d\|_2\leq b\leq\|r\|_2$ give Eq.~\ref{eq:app_effective_bound}. \hfill$\square$

\paragraph{Gradients on the normalized support.}
For the normalized distributions in Eq.~\ref{eq:support}, detaching $q,p_+$ and $\omega$ makes $Z$ constant in differentiation, giving
\begin{equation}
\nabla_\theta\ell(p_\theta)
=(1+\omega)\nabla_\theta\KL(p_\theta\|q_{\mathrm{eff}}).
\end{equation}
The factor $1+\omega$ varies across prefixes and remains part of the equivalent objective when token losses are combined. Algorithm~\ref{fig:app_algorithm} gives the numerical computation, including the tail clamp.

\subsection{Training Algorithm}
\label{app:algorithm}
Algorithm~\ref{fig:app_algorithm} gives the update. The response weights $n_\mu/768$ sum to $192/768=1/4$ and multiply separate microbatch token means.

\begin{figure*}[!t]
\renewcommand{\figurename}{Algorithm}
\centering
\fbox{\begin{minipage}{0.95\textwidth}
\small
\textbf{One \method{} training update (4B student, frozen 27B teacher).}

\smallskip
\noindent\textbf{Inputs.} Pre-update student $\theta_{\mathrm{old}}$, 24 cases, and one teacher intervention assigned to each case. Use $\lambda=10^{-3}$, $\eps=10^{-8}$, support cap $\tau=0.8$, coordinate cap $c=20$, and anchor scale $\eta=0.1$.

\begin{enumerate}[leftmargin=*,itemsep=3pt,topsep=3pt]
\item \textbf{Prepare views and sample on-policy trajectories.}
Select up to 20 images per case. Use clear, unmarked images for the student and clear and degraded views of the same selected images for the teacher. Apply the assigned intervention as in Appendix~\ref{app:method}. Sample eight responses per case from $\theta_{\mathrm{old}}$ at temperature one and top-$p=1$, with a 4,096-token response limit. Save the rollout backend's log probability of each sampled token. Pack the 192 responses into dynamic microbatches.

\item \textbf{Score each sampled prefix and pool the vocabulary.}
For each valid generated position $t$, teacher-force the recorded prefix in the clear-image student and both frozen teacher passes. Select the student's top 100 token IDs at this position. Gather all three models' full-vocabulary log probabilities on those IDs and append each model's own pooled tail using Eq.~\ref{eq:support} and the numerical calculation above. The sampled token's rescored log probability for the backend correction comes from the full vocabulary. Hold the selected IDs fixed and retain a differentiable student vector $p$ for the loss.

\item \textbf{Construct the visual direction and its budget in CLR space.}
Center the pooled log scores over all 101 categories:
\[
\phi_s=C(\sg(\log p)),\qquad \phi_\pm=C(\sg(\log p_\pm)).
\]
With $u=\phi_+-\phi_-$ and $r=\phi_+-\phi_s$, compute
$\beta=\max(\langle r,u\rangle,0)/(\|u\|_2^2+\lambda)$ and $b=\|\beta u\|_2$.

\item \textbf{Allocate the budget and map back to probabilities.}
Set $u^+=\max(u,0)$ and $u^-=\min(u,0)$ coordinatewise. For each sign, compute
\[
s_\pm=\max(\langle r,u^\pm\rangle,0),\qquad
\pi_\pm=\frac{s_\pm}{s_++s_-+\eps},\qquad
\hat u^\pm=\frac{u^\pm}{\|u^\pm\|_2+\eps}.
\]
Set $v=b[\min(\pi_+,\tau)\hat u^++\pi_-\hat u^-]$ and $\Delta=\clip(v,-c,c)$. The cap leaves any excess support budget unallocated. Form the detached target
$\log q=\sg[\operatorname{logsoftmax}(\phi_s+\Delta)]$.

\item \textbf{Match the detached targets with reverse KL.}
Use the original pooled clear-teacher distribution for the anchor. Compute its detached weight from the shift before clipping, $\omega=\sg[\eta\,\clip(1-\|v\|_2/(\|r\|_2+\eps),0,1)]$. At each position compute the category sum
\[
\ell_t=\sum_i p(i)\bigl[\log p(i)-\log q(i)\bigr]
+\omega\sum_i p(i)\bigl[\log p(i)-\log p_+(i)\bigr].
\]
Only $p$ receives gradients. Both terms use the same valid-response mask and backend weight.

\item \textbf{Weight generated tokens and update the student.}
Let $d_t=\log P_{\mathrm{old}}(y_t)-\log P_{\mathrm{rollout}}(y_t)$ and use
$w_t=\sg[\min(2,\exp(\clip(d_t,-20,20)))]$.
The response mask $m_{k,t}$ includes generated explanations and answers and excludes prompt and padding positions. For each microbatch $\mu$, with $n_\mu$ responses and $N_\mu=\sum_{(k,t)\in\mu}m_{k,t}$, accumulate gradients of
\[
\frac{n_\mu}{768}\,
\frac{\sum_{(k,t)\in\mu} m_{k,t}\, w_{k,t}\,\ell_{k,t}}{\max(N_\mu,1)}.
\]
The configured divisor is $96\times8=768$ responses. The current-to-old policy correction is one for this single update. Clip the accumulated gradient norm to one, take one AdamW step, and use the updated student for the next rollout batch.
\end{enumerate}
\end{minipage}}
\caption{One reverse-KL training update. The target construction operates on centered pooled log scores, and the loss matches the resulting distributions at the sampled prefixes.}
\label{fig:app_algorithm}
\end{figure*}

\subsection{Jensen--Shannon Divergence Variant}
For fixed target $q$ and differentiable student $p$, symmetric JSD is
\begin{equation}
\operatorname{JSD}(p,q)=\tfrac12\KL(p\|\tfrac{p+q}{2})+
\tfrac12\KL(q\|\tfrac{p+q}{2}).
\end{equation}
The variant replaces both divergences in Eq.~\mainequationref{eq:loss} with JSD and uses a separate midpoint for each term. Gradients pass through $p$ in both midpoints, and the targets stay detached. The variant uses the image views, ridge alignment, support cap, clipping, and anchor weight specified above.

\clearpage
\section{Experimental Setup}
\label{app:setup}
\subsection{Datasets and Cohort Construction}
\label{app:external}
\paragraph{MedThinkVQA splits.}
We train on 6,689 unique cases and evaluate answer accuracy on the 720-question MedThinkVQA test set~\cite{yao2026medthink}. We repeat 31 training rows to fill 6,720 rows per epoch. Case splits are fixed across experiments. Appendix~\ref{app:method} describes training image selection.

\paragraph{Radiology diagnosis cohorts.}
For ChestAgentBench, PMC-VQA, and MedXpertQA-MM, GPT-6 Luna~\cite{openai_gpt6luna}
screened the questions and original images for radiology diagnosis. These three external subsets and the full MedThinkVQA test split
make up the paired image-removal analysis in Fig.~\ref*{fig:visual_dependency}.
All four cohorts retain their source gold answers.
Appendix~\ref{app:screen_prompt} describes the screening protocol.

\textbf{ChestAgentBench}~\cite{fallahpour2025medrax}\footnote{\url{https://huggingface.co/datasets/wanglab/chest-agent-bench}}
starts from the unsplit release and contributes 160 questions from 89 Eurorad
cases after excluding MedThinkVQA train/test case IDs and exact image matches.
\textbf{PMC-VQA CT/MRI}~\cite{zhang2024pmcvqa}\footnote{\url{https://huggingface.co/datasets/RadGenome/PMC-VQA}}
uses the official v1 \texttt{test.csv}. After cross-version deduplication, we
select 679 questions with CT or MRI tags assigned during image screening
(406 CT, 319 MRI, 46 both) across 597 image or source groups.

\textbf{MedXpertQA-MM}~\cite{zuo2025medxpert} contributes 222 questions
from its official test split. The source \texttt{medical\_task} labels are
\texttt{Diagnosis} for 220 questions and \texttt{Basic Science} for two.

\paragraph{RadFig-VQA.}
The RadFig-VQA~\cite{yamagishi2026radfig}\footnote{\url{https://huggingface.co/datasets/YYama0/RadFig-VQA}}
column in Table~\ref*{tab:matched_baselines} uses 454 questions from the
inferred image-disjoint complement of the published training split. We keep
the original questions, choices, gold answers, and image order.

\paragraph{Region supervision.}
GPT-6 Luna~\cite{openai_gpt6luna} selects and ranks case images. GPT-6.1 Sol~\cite{openai_gpt61sol} generates and refines bounding boxes using the selected images, source clinical history, imaging findings, and the correct answer. The boxes define the regional teacher intervention in Appendix~\ref{app:method}.

\subsection{Models and Training}
\label{app:control_protocol}
\paragraph{Models and optimization.}
The regional runs update all Qwen3.5-4B parameters with a frozen Qwen3.5-27B teacher~\cite{qwen2026models}. One epoch takes 280 updates at 24 cases per update and eight rollouts per case. We sample rollouts with temperature 1 and top-$p=1$. The prompt, response, and context budgets are 8,192, 4,096, and 12,288 tokens, respectively. AdamW warms up over ten steps to a constant learning rate of $2\times10^{-6}$, with weight decay 0.01, $(\beta_1,\beta_2)=(0.9,0.999)$, and gradient-norm clipping at one.

\subsection{Baseline Training}
\label{app:matched_baselines}
The reinforcement-learning and distillation baselines in
Table~\ref*{tab:matched_baselines} update all Qwen3.5-4B parameters.
Unless specified below, they share the batch size, rollout count, training
response limit, and AdamW learning-rate schedule above.
The default distillation teacher is frozen Qwen3.5-27B.

\begin{itemize}[leftmargin=*,nosep]
\item \textbf{Qwen3.5-4B (Base).} We evaluate the released model zero-shot.
\item \textbf{SFT.} We fine-tune on the correct answer letter and evaluate the same trained model on the original-order MedThinkVQA test, the five cyclic layouts, and all four external cohorts.
\item \textbf{GRPO~\cite{shao2024deepseekmath}.} We use binary multiple-choice
correctness rewards, group-standardized advantages, symmetric clipping, and a
0.04 KL penalty to the frozen initial policy.
\item \textbf{Med-R1~\cite{lai2026medr1}.} We use the released per-response objective with a reward for a correct answer line. We train for one epoch with four cases and four rollouts per case, temperature 0.7, and a 256-token response limit.
\item \textbf{Standard OPD~\cite{agarwal2024gkd}.} We use fully on-policy
reverse-KL GKD with identical clear views for student and teacher, on the
student's top 100 tokens plus a tail bucket.
\item \textbf{Vision-OPD~\cite{yuan2026visionopd}.} We retain symmetric JSD and a
4B EMA self-teacher (update rate 0.05). The student sees ROI-marked full images
and the teacher sees $2\times$ region crops, with full-frame inputs for
unannotated views.
\item \textbf{VA-OPD~\cite{liu2026vaopd}.} Clear versus pixelated teacher views
define the visual advantage used to reweight rollouts and split reverse-KL
weight equally between the top 20\% of tokens and the rest.
\item \textbf{Med-OPD~\cite{qian2026medopd}.} We port the released CT recipe,
retaining teacher-only answer hints and the format reward. The clear--degraded
contrast weights tokens and rollouts for top-16 reverse-KL distillation toward
the clear-view teacher.
\item \textbf{V-Zero~\cite{sun2026vzero}.} We retain the released answer-label-free
evidence gate and sampled-token objective. The teacher receives the full images together with ROI crops where available
and negative views.
\item \textbf{Decomposed OPD~\cite{yoon2026decomposed}.} We reconstruct visual
gradient steering from image-conditioned and image-free passes, with reverse
KL for the teacher and visual target and a language-preservation term gated
at the within-response 70th percentile of visual dependence.
\item \textbf{VAD~\cite{zhang2026vad}.} We follow the published recipe and retain target
reconstruction, JSD, and complete-update loss normalization. The student
sees ROI-marked full images and the frozen 27B teacher sees paired clear and
degraded crops. The released schedule uses 96 cases per update, eight rollouts
per case, and a 1,024-token response limit.
\end{itemize}

\subsection{Inference and Answer Scoring}
\paragraph{External cohorts.}
We present images in source order with a multiple-choice prompt, a 32,768-token
context, and a 16,384-token generation limit. Adapted models decode greedily. Base in Table~\ref*{tab:matched_baselines}
uses sampling with temperature 1,
top-$p=1$, top-$k=40$, and a presence penalty of 2. We average the number of
correct answers across five runs and round to the nearest integer before computing accuracy.

\paragraph{MedThinkVQA.}
Evaluation uses up to 20 full-field views, a 4,096-token response limit, and
strict final-answer parsing. As a fallback for Med-OPD's native format, the
scorer accepts a complete terminal \texttt{<answer>} tag containing one
valid option letter in a normally terminated response. The zero-shot
Qwen3.5-27B entry in Table~\ref*{tab:medthink_rank} uses the original option order, source image
sets, a 16,000-token response limit, and a
separate answer parser.

Accuracy uses the full question count. Invalid, missing, and ambiguous
answers count as incorrect, including outputs that end before a final
answer can be parsed. Appendix~\ref{app:prompts}
gives the input templates. Appendix~\ref{app:error_analysis} defines the
rationale-audit metrics.

\clearpage
\section{Additional Results and Analyses}
\label{app:results}
\label{app:diagnostics}

\subsection{Token-Target Analysis}
\label{app:token_protocol}
For Fig.~\ref*{fig:token_corrections}, we follow the token-level analysis of
VAD~\cite{zhang2026vad}. We sample training cases equally across image-count
strata and uniformly sample non-special token positions from each case's Base
response. All correction vectors use the same prefixes and student
distributions. The direct OPD target is the clear-view teacher distribution.
We retain prefixes where each vector has at least five token changes with
absolute magnitude above $10^{-6}$.

In panel~(a), word size reflects how much a token form's share of the
normalized top-five correction magnitude exceeds its share in the other
component. Panel~(b) averages the top-five category proportions across
cases, then renormalizes over the categorized tokens. Panel~(c) shows selected examples
from forms that occur in at least 20 training cases. Each change is measured
relative to the mean absolute change across candidate tokens for that
prefix and target.

\subsection{Rationale Evaluation}
\label{app:error_analysis}
\paragraph{Automatic scoring protocol.}
We score each method's correct, parseable, non-truncated MedThinkVQA
responses that contain a rationale.
GPT-6.1 Sol sees one rationale at a time, together with
the question, original images, captions, and reference findings. We hide
the method and remove the final answer line. The judge selects up to
three question-relevant findings from the question and reference evidence
separately for each response, including responses to shared questions.
For rationales with sufficient reference evidence and a nonempty
checklist, coverage is the mean fraction of checklist findings described
accurately. The pooled contradiction rate divides the
number of contradicted visual assertions by all visual assertions,
including unverifiable ones.
Med-R1 generates answer-only responses. Appendix~\ref{app:judge_prompt}
summarizes the scoring rules and lists the fields used in these metrics.

\begin{table}[!htb]
\centering
\small
\setlength{\tabcolsep}{4pt}
\begin{tabular*}{\columnwidth}{@{\extracolsep{\fill}}lrr@{}}
\toprule
Method & \shortstack{Finding\\coverage $\uparrow$} & \shortstack{Pooled\\contradiction $\downarrow$} \\
\midrule
GRPO & 42.99 & 23.26 \\
Standard OPD & 52.45 & 19.89 \\
Vision-OPD & 50.40 & 21.48 \\
VA-OPD & 49.37 & 19.98 \\
Med-OPD & 51.08 & 20.16 \\
V-Zero & 51.58 & 19.17 \\
Decomposed OPD & 47.64 & \textbf{18.22} \\
VAD & 54.43 & 22.23 \\
\midrule
\rowcolor{blue!5}
\textbf{\method{}} & \textbf{55.31} & 19.14 \\
\bottomrule
\end{tabular*}
\caption{\textbf{Visual evidence in correct MedThinkVQA rationales.} Both metrics are percentages from each method's eligible responses, which GPT-6.1 Sol scored with the original images.}
\label{tab:rationale_error_analysis}
\end{table}

\paragraph{Full-set and shared-question comparisons.}
Figure~\ref*{fig:rationale_error_analysis} and
Table~\ref{tab:rationale_error_analysis} use each method's eligible
responses. On these sets, \method{} has coverage higher than GRPO by
12.32 percentage points (95\% question-clustered CI $[9.24,15.40]$) and
pooled contradiction lower by 4.12 points (CI $[1.99,6.24]$).
The coverage differences versus Standard OPD and VAD are 2.86 and 0.88
points, with nominal intervals of $[-0.09,5.80]$ and $[-1.93,3.69]$,
respectively.

On questions shared with each comparator, coverage is
2.65 points higher than VAD (233 questions, CI $[-0.16,5.45]$) and
9.70 points higher than GRPO (177 questions, CI $[6.09,13.31]$).

\subsection{Regional and Global Training Mixtures}
\label{app:mixtures}
\begin{table}[!htb]
\centering
\small
\setlength{\tabcolsep}{2.5pt}
\begin{tabular*}{\columnwidth}{@{\extracolsep{\fill}}lrr@{}}
\toprule
Regional:global & Acc. (\%) & Unparsed \\
\midrule
$25{:}75$ across cases & 45.83 & 35 \\
$50{:}50$ across cases & 44.03 & 62 \\
$75{:}25$ across cases & 43.06 & 68 \\
$50{:}50$ within case & 45.00 & 43 \\
\bottomrule
\end{tabular*}
\caption{\textbf{Regional and global training mixtures.}
Across-case ratios give the percentages of cases assigned each degradation.
Within-case mixing assigns four rollouts per case to each degradation.
Each run trains for one epoch (280 updates).
Evaluation uses the same annotation-independent image selection, greedy
decoding, and 4,096-token response limit on 720 MedThinkVQA questions.
Unparsed answers are scored incorrect.}
\label{tab:rg_mixtures}
\end{table}

Table~\ref{tab:rg_mixtures} reports one ablation series that varies the
assignment of regional and global degradation under a shared training and
evaluation protocol.

\clearpage
\subsection{Sensitivity to ROI Location}
\label{app:roi_location}
We sampled 144 cases with annotated regions from a held-out MedThinkVQA pool
disjoint from the test set, stratifying by image count. Before model scoring,
we retained 131 cases where a finding phrase from the Base response and an
edited alternative formed a supported--conflicting pair that could be judged
against the case findings and captions.
After the same prefix, we scored both on clear
images and after degrading the annotated ROI or an equal-area shifted
mask. Pixels outside the mask and unannotated views stayed clear.

\begin{table}[!htb]
\centering
\small
\setlength{\tabcolsep}{2pt}
\begin{tabular*}{\columnwidth}{@{\extracolsep{\fill}}lrr@{}}
\toprule
Degraded region & All 131 cases & Low overlap (95) \\
\midrule
Annotated ROI & $0.086$ & $0.088$ \\
Shifted mask & $0.017$ & $-0.003$ \\
\midrule
Paired difference & $\mathbf{0.068}$ & $\mathbf{0.091}$ \\
95\% CI & $[0.013,0.119]$ & $[0.044,0.140]$ \\
\bottomrule
\end{tabular*}
\caption{\textbf{Effect of mask location on the frozen 27B teacher.}
Each entry in the first two rows is the drop from the clear-image margin
(supported minus conflicting mean log probability, in nats per token).
Intervals use 10,000 paired case bootstrap resamples.}
\label{tab:roi_location}
\end{table}

Degrading the annotated region reduced the teacher's preference for
the supported finding more than shifting the mask
(Table~\ref{tab:roi_location}). In the 95 cases with at most 10\% ROI
overlap and pixel changes under both masks on every affected view, the
shifted mask left the margin close to its clear-image value.

On clear images, the across-case 25:75 student in Table~\ref{tab:rg_mixtures}
and an independent repeat exceeded update-matched VAD's mean margin by 0.136
and 0.137 nats per token, respectively. They ranked the supported phrase first on 94 and 95 of
131 cases (VAD, 94). Their mask-location effects differed from VAD's by
$-0.011$ and $-0.008$ nats per token (both 95\% intervals include zero).

\newpage
\subsection{External Accuracy by Image Count}
\label{app:regional_transfer}
We compare regional \method{}, which degrades annotated regions within
full-field teacher views, with crop-based VAD. Both use the same 4B
initialization, frozen 27B teacher, and training cases for 280 updates
(24 cases per update, eight rollouts per case). \method{} uses reverse KL
and VAD uses JSD. Both are evaluated on the original images using the
scoring protocol in \hyperlink{subsection.B.4}{Appendix~B.4}.

The seven cohorts comprise ChestAgentBench (160), MedXpertQA-MM (222),
and RadFig-VQA (454) from Appendix~\ref{app:external}, alongside
\href{https://aclanthology.org/2026.emnlp-main.2482/}{MedFrameQA} (575),
\href{https://huggingface.co/datasets/seongsubae/KorMedMCQA-V}{KorMedMCQA-V} (213),
\href{https://aclanthology.org/2025.findings-naacl.402/}{WorldMedQA-V} (70),
and MMMU Health and Medicine~\cite{yue2024mmmu} (66).

\begin{table}[!htb]
\centering
\footnotesize
\setlength{\tabcolsep}{2pt}
\begin{tabular*}{\columnwidth}{@{\extracolsep{\fill}}lrrrr@{}}
\toprule
& \multicolumn{2}{c}{All questions}
& \multicolumn{2}{c}{\shortstack{Both answers parseable\\and untruncated}} \\
\cmidrule(lr){2-3}\cmidrule(l){4-5}
Images & $n$ & $\Delta$ [95\% CI] & $n$ & $\Delta$ [95\% CI] \\
\midrule
All & 1,760 & $+3.75\ [1.64,5.91]$ & 1,589 & $+2.01\ [-0.21,4.32]$ \\
One & 992 & $+2.62\ [-0.10,5.43]$ & 911 & $+0.11\ [-2.63,2.94]$ \\
Two or more & 768 & $+5.21\ [1.89,8.90]$ & 678 & $+4.57\ [0.81,8.62]$ \\
\bottomrule
\end{tabular*}
\caption{\textbf{Accuracy by image count.}
$\Delta$ is \method{} minus crop-based VAD in percentage points. The
all-question analysis scores unparseable answers as incorrect. Intervals
use 10,000 paired bootstrap resamples of source groups within each cohort.}
\label{tab:regional_transfer}
\end{table}

Across all questions, accuracy was 53.24\% for regional \method{} and 49.49\%
for crop-based VAD (Table~\ref{tab:regional_transfer}). The observed gain was
larger on multi-image questions. As a sensitivity analysis, we restricted
the comparison to questions where both answers were parseable and untruncated. The multi-image difference remained positive, and the
overall interval in this subset included zero.

\onecolumn
\section{Case Studies}
\label{app:cases}

These MedThinkVQA test cases illustrate how explanations can differ
when the diagnosis is correct (Appendix~\ref{app:error_analysis}).
In each case, all three models received the same images and clinical
history and chose the correct diagnosis. The panels link to the original CT views and quote excerpts from
the generated explanations.

\begingroup
\definecolor{caseInk}{HTML}{30495D}
\definecolor{caseBorder}{HTML}{CCD5DC}
\definecolor{caseEvidence}{HTML}{EAF4F0}
\definecolor{caseNote}{HTML}{FCF8EF}
\tcbset{case box/.style={boxrule=.4pt,arc=2pt,boxsep=0pt,
  left=6pt,right=6pt,top=4pt,bottom=4pt,
  before skip=4pt,after skip=0pt,fontupper=\small}}
\newtcolorbox{CaseCard}[1]{case box,colback=white,colframe=caseInk,
  colbacktitle=caseInk,coltitle=white,fonttitle=\bfseries,
  title={#1},toptitle=2.5pt,bottomtitle=2.5pt,
  left=8pt,right=8pt,top=5pt,bottom=5pt,before skip=7pt}
\newtcolorbox{CaseAnswer}{case box,colback=caseEvidence,colframe=caseEvidence}
\newtcolorbox{CaseExcerpt}[1]{case box,colback=white,colframe=caseBorder,
  colbacktitle=caseBorder!35!white,coltitle=caseInk,fonttitle=\small\bfseries,
  title={#1},toptitle=1.5pt,bottomtitle=1.5pt}
\newtcolorbox{CaseReading}{case box,colback=caseNote,colframe=caseNote}
\newcommand{\CaseView}[1]{%
  \begin{minipage}[t]{.486\linewidth}
    \centering
    \vspace{2pt}{\footnotesize #1\par}
  \end{minipage}}

\begin{CaseCard}{D.1\enspace Fascial gas and an axillary lymph node}
Worsening breast pain, erythema, and swelling despite antibiotics.
\begin{CaseAnswer}
\textbf{Correct answer for all three models} \enspace D. Necrotising fasciitis
\end{CaseAnswer}
\smallskip
\noindent\begin{minipage}[t]{.52\linewidth}
\vspace{0pt}
\noindent\textbf{CT views} \enspace\href{https://www.eurorad.org/case/18758}{Eurorad images}\par
\CaseView{\textbf{View 4} \enspace Sagittal CT\\
Gas tracks along the fascia.}\hfill
\CaseView{\textbf{View 5} \enspace Axial CT\\
The arrow marks an axillary node.}
\end{minipage}\hfill
\begin{minipage}[t]{.46\linewidth}
\vspace{0pt}
\begin{CaseExcerpt}{\method{}}
``The arrow in Image 5 points to \textbf{a vessel that appears thrombosed
or surrounded by inflammatory changes}, which can occur in severe
infections.''
\end{CaseExcerpt}
\begin{CaseExcerpt}{VAD}
``The arrow points to a small, enhancing nodule within the soft tissue
mass. This could represent \textbf{a phlegmon or a small abscess cavity}, \ldots''
\end{CaseExcerpt}
\begin{CaseExcerpt}{Vision-OPD}
``Arrow points to a \textbf{gas-filled structure within the breast tissue}
--- again, indicative of gas-forming infection.''
\end{CaseExcerpt}
\end{minipage}
\begin{CaseReading}
\textbf{Image evidence.} Fascial gas in View~4 supports the diagnosis.
In View~5, the arrow marks an axillary node. \method{} describes a
vessel, VAD suggests a phlegmon or abscess, and Vision-OPD describes
a gas-filled structure.
\end{CaseReading}
\vspace{3pt}
{\footnotesize Images and reference findings from Dourado et al.,
\href{https://doi.org/10.35100/eurorad/case.18758}{Eurorad 18758},
Figs.~3--4. Images \textcopyright{} Department of Radiology, Hospital de S\~ao
Jo\~ao, ULS S\~ao Jo\~ao, Porto, 2023
(\href{https://creativecommons.org/licenses/by-nc-sa/4.0/}{CC BY-NC-SA 4.0}).\par}
\end{CaseCard}

\begin{CaseCard}{D.2\enspace Renal vein compression on CT}
Atraumatic pain and swelling of the left testis.
\begin{CaseAnswer}
\textbf{Correct answer for all three models}\enspace
B. Nutcracker syndrome with secondary varicocele and spontaneous scrotal haematoma
\end{CaseAnswer}
\smallskip
\noindent\begin{minipage}[t]{.52\linewidth}
\vspace{0pt}
\noindent\textbf{CT views} \enspace\href{https://www.eurorad.org/case/19266}{Eurorad images}\par
\CaseView{\textbf{View 3} \enspace Axial CT\\
The left renal vein narrows between the arteries.}\hfill
\CaseView{\textbf{View 4} \enspace Sagittal CT\\
The arrow shows the same compression.}
\end{minipage}\hfill
\begin{minipage}[t]{.46\linewidth}
\vspace{0pt}
\begin{CaseExcerpt}{\method{}}
``The arrow indicates the \textbf{left renal vein being compressed}
as it passes under the aorta.''
\end{CaseExcerpt}
\begin{CaseExcerpt}{VAD}
``The arrow points to the \textbf{left gonadal vein}, which appears dilated
and tortuous as it ascends towards the renal vein.''
\end{CaseExcerpt}
\begin{CaseExcerpt}{VA-OPD}
``The sagittal CT scan (Image 4) confirms a \textbf{large, hyperdense collection}
extending along the left renal vein and into the scrotum.''
\end{CaseExcerpt}
\end{minipage}
\begin{CaseReading}
\textbf{Image evidence.} \method{} identifies the compressed left renal
vein in View~4. VAD assigns that arrow to the gonadal vein. VA-OPD describes an extension into the scrotum outside the
field of view.
\end{CaseReading}
\vspace{3pt}
{\footnotesize Images and reference findings from Declerck and Claikens,
\href{https://doi.org/10.35100/eurorad/case.19266}{Eurorad 19266},
Fig.~2a--b. Images \textcopyright{} Department of Radiology, AZ Oostende,
Ostend, Belgium, 2024
(\href{https://creativecommons.org/licenses/by-nc-sa/4.0/}{CC BY-NC-SA 4.0}).\par}
\end{CaseCard}
\endgroup

\paragraph{Illustrative CT in the main paper.}
The marked nodule in main-paper Figs.~\ref*{fig:motivation}
and~\ref*{fig:method} is from case LIDC-IDRI-0057 in The Cancer Imaging
Archive~\cite{armato2015lidcidri,armato2011lidcidri,clark2013tcia}
(dataset DOI: \href{https://doi.org/10.7937/K9/TCIA.2015.LO9QL9SX}{10.7937/K9/TCIA.2015.LO9QL9SX})
(\href{https://creativecommons.org/licenses/by/3.0/}{CC BY~3.0}).
The display images are windowed and cropped. For the degraded view, we
downsample the axial image to 10\% of its dimensions and restore it,
replacing only the pixels in the marked region. The companion coronal
reformat remains clear. The authors acknowledge the National Cancer Institute and the Foundation for the
National Institutes of Health, and their critical role in the creation of the free
publicly available LIDC/IDRI Database used in this study.

\onecolumn
\section{Prompts}
\label{app:prompts}
A hooked arrow marks a line that wraps in print.

\begingroup
\BeforeBeginEnvironment{PromptPanel}{\par\begingroup\nolinenumbers}
\AfterEndEnvironment{PromptPanel}{\par\endgroup}
\newtcolorbox{PromptPanel}[1]{%
  title={#1},width=\linewidth,colframe=blue!50!black,colback=blue!5!white,
  breakable,title after break={#1 (continued)},
  before skip=7pt,after skip=7pt,top=1.6mm,bottom=1.6mm,
  fonttitle=\normalfont\fontsize{10.95}{13.6}\selectfont,
  fontupper=\normalfont\fontsize{9}{10}\selectfont}
\newcommand{\PromptRole}[1]{\par\noindent\textbf{#1}\par\nobreak}
\renewcommand{\ttdefault}{zi4}
\fvset{fontfamily=zi4,breaklines=true,breakanywhere=true,
  breaksymbolleft={\fontsize{6}{7}\selectfont\ensuremath{\hookrightarrow}}}

\subsection{Training and Answer Generation}
\begin{PromptPanel}{MedThinkVQA training and test prompt}
\PromptRole{Purpose}
The standard training prompt and held-out test evaluator use a single user message with the case history and five options. The \texttt{\{image\_markers\}} placeholder expands to one \texttt{<image>} marker per selected image, on separate lines and in order. The evaluator places the corresponding image at each marker. The case title line is omitted when empty.
\PromptRole{User Prompt Template}
\begin{Verbatim}
{image_markers}

Case: {title}
Clinical history:
{clinical_history}

Options:
A. {option_a}
B. {option_b}
C. {option_c}
D. {option_d}
E. {option_e}

Analyze the provided medical images and clinical history. Select the single best answer. Briefly explain your reasoning, then end with exactly one final line in the form `Answer: <LETTER>`, where <LETTER> is A, B, C, D, or E.
\end{Verbatim}
\end{PromptPanel}

\begin{PromptPanel}{Med-R1 answer-only training}
\PromptRole{Purpose}
For the answer-only run, the final instruction in the training message is replaced by the following text.
\PromptRole{Replacement Instruction}
\begin{Verbatim}
Select the single best answer from the medical images and clinical history. Output exactly one line in the form Answer: <LETTER>, where <LETTER> is A, B, C, D, or E. Do not output reasoning, explanations, tags, or any other text.
\end{Verbatim}
\end{PromptPanel}

\begin{PromptPanel}{Med-OPD teacher prompt suffix}
\PromptRole{Purpose}
The teacher receives the following suffix during training, with \texttt{\{gt\}} replaced by the reference answer letter. The suffix is preceded by two line breaks and followed by one.
\PromptRole{Teacher Prompt Suffix}
\begin{Verbatim}
[Then, reason with the specific visual features step by step as usual and arrive at this right answer {gt} with proper justification. Put your entire reasoning process inside <think> </think> tags, and put ONLY the final answer {gt} inside <answer> </answer> tags, i.e. output strictly as <think> your reasoning </think><answer> {gt} </answer>.]
\end{Verbatim}
\end{PromptPanel}

\Needspace{14\baselineskip}
\begin{PromptPanel}{External multiple-choice evaluation}
\PromptRole{Purpose}
The user message contains the source-ordered images followed by the rendered question and options. For paired image removal, the user message retains its text and drops the image entries. The system message is shared by the full-image and image-free conditions.
\PromptRole{System Prompt}
\begin{Verbatim}
You are answering a single-choice medical imaging question. Use the supplied images and question, including any clinical context. Select exactly one of the option labels shown. You may explain your reasoning before your final answer. Finish with a separate final line in the exact form Answer: <LABEL>, replacing <LABEL> with the selected option label, not the option text. Write nothing after that final answer line.
\end{Verbatim}
\end{PromptPanel}

\subsection{External-Cohort Screening}
\label{app:screen_prompt}
For the ChestAgentBench, PMC-VQA, and MedXpertQA-MM subsets in
Appendix~\ref{app:external}, screening used the question and answer choices
to identify diagnostic tasks and checked the supplied images for human
radiology. The screen excluded items flagged for mixed radiology and
nonradiology images or visible text in an image that stated a candidate
diagnosis. Items with unresolved screening decisions were also excluded.

\Needspace{16\baselineskip}
\subsection{Automatic Rationale Judge}
\label{app:judge_prompt}
\begin{PromptPanel}{Visual-evidence scoring}
\PromptRole{Inputs}
GPT-6.1 Sol~\cite{openai_gpt61sol} received one blinded rationale with the
JSON fields \texttt{question}, \texttt{captions}, \texttt{findings}, and
\texttt{rationale}. The original case images followed in view-number order. The judge treated
these inputs, including any text in the images, as quoted data.

\PromptRole{Scoring rules}
The judge selects up to three distinct observable findings relevant to the
question using only the question and reference evidence. It counts the
findings accurately described in the rationale and marks the evidence
sufficient if at least one such finding is available.

The judge counts each distinct substantive visual assertion once, keeping its
location, view, modality, and time in scope. An assertion is supported if the
reference entails it, contradicted if the reference explicitly conflicts with
it, and unverifiable if the evidence is silent, ambiguous, or internally
inconsistent. Silence does not establish absence. Accurate paraphrases and justified generalizations count as
supported. The judge ignores the final diagnosis or answer choice, generic
medical facts, and writing style.

\PromptRole{JSON fields used in the reported metrics}
Appendix~\ref{app:error_analysis} defines the metric aggregation.
\begin{Verbatim}
{
  "evidence_sufficient": {"type": "boolean"},
  "key_findings_total": {"type": "integer", "minimum": 0, "maximum": 3},
  "key_findings_covered": {"type": "integer", "minimum": 0, "maximum": 3},
  "supported": {"type": "integer", "minimum": 0},
  "contradicted": {"type": "integer", "minimum": 0},
  "unverifiable": {"type": "integer", "minimum": 0}
}
\end{Verbatim}
\end{PromptPanel}
\endgroup

\end{document}